\documentclass[letterpaper, 10 pt, conference]{ieeeconf}  %

\IEEEoverridecommandlockouts                              %

\usepackage{graphicx}
\usepackage{amsmath}
\usepackage{amssymb}
\usepackage{booktabs}
\usepackage{multirow}
\usepackage{placeins}
\usepackage{balance}
\usepackage[table]{xcolor}
\usepackage{fontspec}
\definecolor{best}{RGB}{219,233,244}
\title{\LARGE \bf
    Learning Snake Robot Locomotion over Challenging Terrain \\
    with Adversarial Motion Priors
}

\author{Kota Tsuruhara$^{1}$, Ryo Ariizumi$^{1}$, and Motoyasu Tanaka$^{2}$%
\thanks{\mbox{\fontsize{7.6}{9}\selectfont This work was supported by JSPS KAKENHI Grant Number JP25K03203.}}%
\thanks{$^{1}$K. Tsuruhara and R. Ariizumi are with Tokyo University of Agriculture and Technology, Japan.
E-mail: {\tt\small s260792q@st.go.tuat.ac.jp}; {\tt\small ryoariizumi@go.tuat.ac.jp}.}%
\thanks{$^{2}$M. Tanaka is with The University of Electro-Communications, Japan.
E-mail: {\tt\small mtanaka@uec.ac.jp}.}}

\begin{document}

\maketitle
\thispagestyle{empty}
\pagestyle{empty}

\begin{abstract}
Snake robots can access confined environments, but conventional geometric controllers often require terrain-specific gait design and parameter tuning.
We present a reinforcement-learning framework that incorporates an analytic 3D-pedal wave as an adversarial motion prior.
We also introduce Snake Base Estimator, which provides a stable whole-body state representation for privileged training.
The resulting single policy traverses challenging terrain without explicit gait switching.
Across three unseen terrain families, it achieves a 79.3\% traversal success rate, outperforming geometric baselines.
Although removing the motion prior improves success on the most difficult unseen terrains in simulation, it produces high-frequency, low-amplitude joint motions.
Frequency and smoothness analyses show that the motion prior preserves the characteristic rhythmic structure of the reference gait while suppressing high-frequency joint jitter.
On the physical robot, the policy without the motion prior fails on a step obstacle, whereas the proposed policy successfully traverses it while maintaining coordinated undulation.
These results show that analytic gaits can serve as effective motion priors for terrain-adaptive snake locomotion.
\end{abstract}

\section{INTRODUCTION}
\begin{figure}[t]
  \centering
  \includegraphics[width=0.92\linewidth]{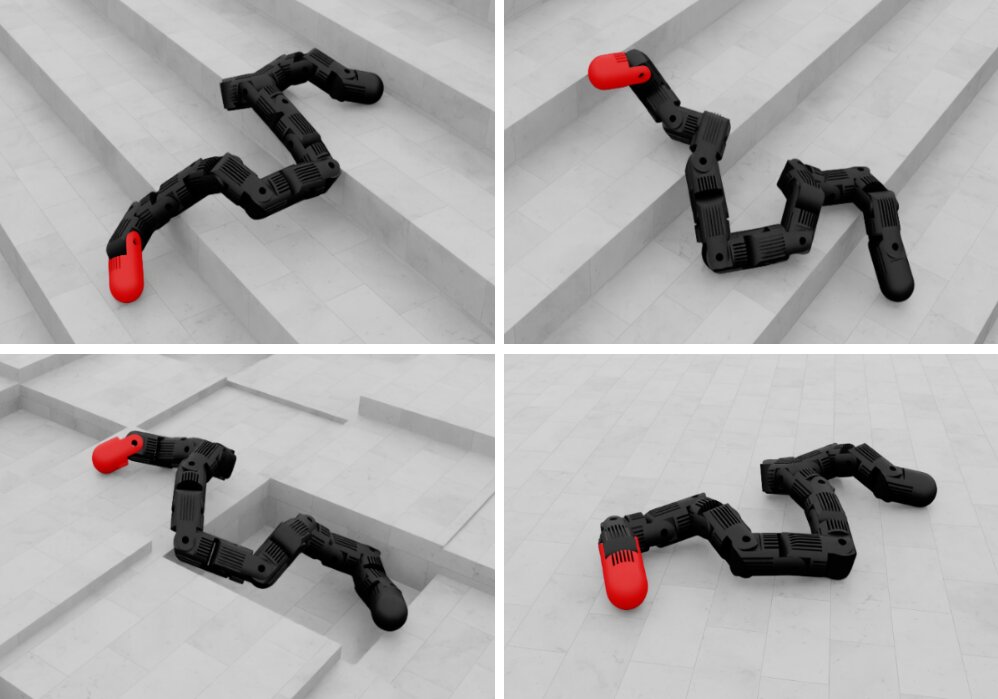}
  \caption{Robust snake robot locomotion over challenging terrain achieved by the proposed method.}
  \label{fig:top_fig}
\end{figure}

Snake robots (Fig.~\ref{fig:top_fig}) offer a slender, articulated body for inspecting confined spaces, including gaps in rubble where human access is difficult or hazardous.
Many model-based geometric gaits have enabled snake robots to negotiate complex environments~\cite{crawler_gait, takemori_ladder, takemori_hoop, takemori_helical_rolling, takanashi}.
Despite these advances, practical deployment still faces two key challenges.

The first challenge is gait selection and switching.
Different terrain conditions often require different gait patterns or parameter settings.
This makes it difficult to select an appropriate motion in complex environments.
Reinforcement learning (RL) has been explored for snake robot locomotion~\cite{bing_ijcai, shi_ifac, sartoretti_tro, rl_snake1, rl_snake2}.
However, task-level rewards alone do not guarantee coordinated undulatory motion.
A policy can satisfy traversal objectives through uncoordinated or high-frequency motions rather than a stable gait.

The second challenge is representing whole-body motion in a highly articulated snake robot.
Unlike legged robots with a well-defined base link, a snake robot continuously deforms along its entire body.
Joint states describe the robot's instantaneous shape, but not the whole-body movement over the ground or the robot's current gait phase.

To address these challenges, we propose an RL framework combining an analytic 3D-pedal wave motion prior and Snake Base Estimator.
The analytic gait is incorporated through adversarial motion priors (AMP) as a motion-structure regularizer.
It encourages coordinated undulation while allowing the policy to adapt its body motion to the terrain.
Snake Base Estimator provides a virtual whole-body state for privileged training.
The resulting controller traverses challenging terrain with a single policy without explicit gait switching, using only proprioceptive sensing.

The main contributions of this work are as follows:
\begin{itemize}
    \item \textbf{Single-policy locomotion over challenging terrain:}
    We develop a single RL policy that traverses multiple challenging terrains with the same parameters and without explicit gait switching.

    \item \textbf{Analytic gait as an adversarial motion prior:}
    We incorporate an analytic 3D-pedal wave into AMP as a motion prior, allowing terrain-dependent body adaptation while preserving coordinated undulation.

    \item \textbf{Snake Base Estimator for whole-body state estimation:}
    We introduce Snake Base Estimator, which provides stable whole-body motion information for reinforcement learning.
\end{itemize}
\section{RELATED WORK}
\begin{figure*}[t]
  \centering
  \includegraphics[width=0.90\linewidth]{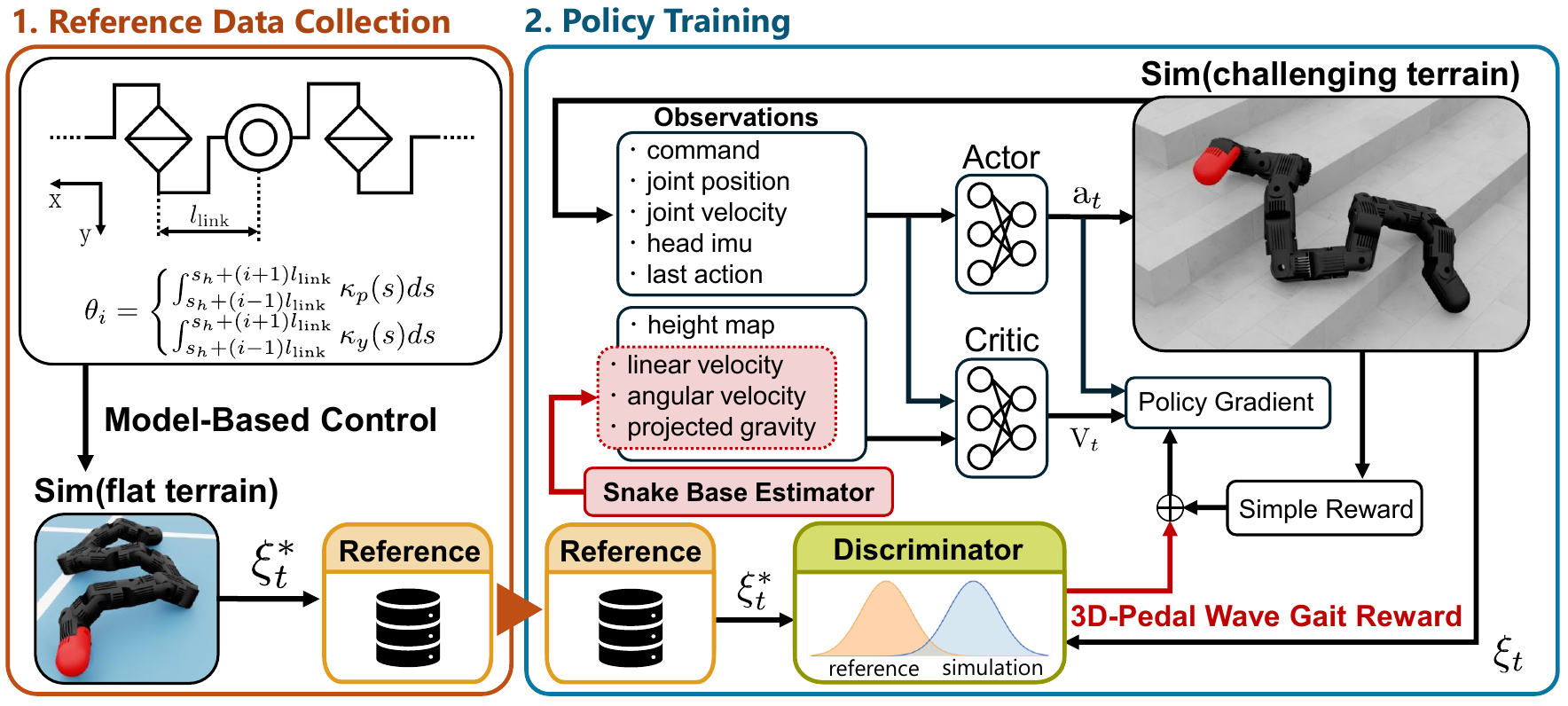}
  \caption{Overview of the proposed framework. The system consists of two main phases: (1) Reference Data Collection, where the ideal 3D-pedal wave motion is generated on flat terrain using a kinematic model, and (2) Policy Training, where an Actor-Critic architecture learns to traverse challenging terrain. Snake Base Estimator and the height map serve as privileged observations for the critic, and a discriminator computes a gait reward from the reference data to maintain natural locomotion.}
  \label{fig:method_overview}
\end{figure*}
\subsection{Model-Based Control of Snake Robots}
Snake robot locomotion has traditionally relied on geometric models that represent the body as a continuous curve and derive joint configurations from its geometry~\cite{crawler_gait, takemori_ladder, takemori_hoop, takemori_helical_rolling, takanashi, yamada}.
Such approaches enable diverse locomotion modes through predefined body shapes or curvature profiles~\cite{takemori_ladder, takemori_hoop, takemori_helical_rolling, yamada}.
However, their performance often depends on environment-specific gait design and parameter tuning.
For example, the crawler gait~\cite{crawler_gait} can traverse challenging terrain but requires careful tuning of its shape parameters for different environments.
Shape-based compliant control~\cite{travers_shape, travers_rss} adapts these parameters online through torque feedback, but the adaptation remains constrained to a predefined shape basis and gait-specific compliance gains.
Moreover, geometric models do not account for complex contact effects such as friction and slippage, motivating learning-based approaches for terrain-adaptive locomotion.

In addition to gait design, representing the motion of a continuously deforming snake robot also poses a fundamental challenge.
Rollinson et al.~\cite{rollinson_vc} introduced the virtual chassis, which defines a body frame from the principal axes of the link positions to separate internal shape changes from external motion.
We build on this representation in Snake Base Estimator to provide a consistent virtual base state for reinforcement learning.

\subsection{Learning-Based Control of Snake Robots}
Prior work has applied learning to energy-efficient slithering~\cite{bing_ijcai}, terrestrial and aquatic gaits~\cite{shi_ifac}, CPG-based locomotion~\cite{liu_tro, liu_cpg}, decentralized shape adaptation~\cite{sartoretti_tro}, navigation~\cite{rl_snake1}, and joint-level control~\cite{rl_snake2}.
However, these studies target different objectives and settings and do not evaluate single-policy traversal across multiple challenging terrains.
We therefore compare against the crawler gait~\cite{crawler_gait}, a geometric gait designed for rough-terrain traversal.
Unlike existing learning-based approaches, our method uses an analytic gait as a motion prior for terrain-adaptive locomotion.

\subsection{Learning Legged Locomotion}
RL has enabled robust legged locomotion on challenging terrain~\cite{choi_deformable, lee_challenging, miki_perceptive}, but these methods often rely on carefully engineered reward functions.
Designing rewards for natural motion remains laborious.
AMP~\cite{peng_amp} uses a discriminator to evaluate similarity to reference motions, reducing reliance on hand-crafted rewards in legged locomotion~\cite{escontrela_amp, wu_amp, lerario_amp}.
We leverage this framework to handle the complex kinematics of snake robots.

\subsection{Learning with Privileged Information}
Privileged observations that are available only in simulation can provide additional state information and improve policy learning.
Asymmetric actor--critic architectures use such privileged information only for the critic, while the actor relies solely on deployable observations~\cite{pinto_asym, dreamwaq}.
We adopt this framework so that Snake Base Estimator and terrain height samples can facilitate policy optimization without being required during deployment.

\section{METHOD}

Our framework (Fig.~\ref{fig:method_overview}) learns terrain-adaptive locomotion for a snake robot with alternating pitch and yaw joints, using only proprioceptive sensing during execution.
An AMP reward derived from the analytic 3D-pedal wave~\cite{pedal_wave} encourages coordinated undulation.

\subsection{Reinforcement Learning Problem Formulation}

We formulate snake robot locomotion as a partially observable Markov decision process and train a velocity-conditioned policy using proximal policy optimization (PPO)~\cite{ppo} with an asymmetric actor--critic architecture~\cite{pinto_asym, dreamwaq}.
The velocity command $\boldsymbol{v}_t^{\mathrm{cmd}}=[v_{x,t}^{\mathrm{cmd}},v_{y,t}^{\mathrm{cmd}},\omega_{z,t}^{\mathrm{cmd}}]^\top$ at time step $t$ consists of the commanded forward velocity $v_{x,t}^{\mathrm{cmd}}$, lateral velocity $v_{y,t}^{\mathrm{cmd}}$, and yaw rate $\omega_{z,t}^{\mathrm{cmd}}$, expressed in the local body frame defined by Snake Base Estimator (Section~\ref{subsec:estimator}).

\noindent\textbf{Observation Space:}
Following the asymmetric actor--critic design, the actor and critic receive different observation sets.
The actor receives only quantities available during deployment, including the velocity command, joint positions and velocities, the previous action, and angular velocity and projected gravity obtained from a head-mounted IMU.
The critic receives the actor observations together with privileged information available only during simulation, including whole-body linear and angular velocities and projected gravity from the Snake Base Estimator, as well as terrain height samples.

\noindent\textbf{Action Space:}
The policy outputs joint-position offsets $\mathbf{a}_t$ for all actuated joints.
These offsets define the targets of the joint configuration:
\begin{equation}
    \boldsymbol{\theta}_t^{\mathrm{target}}
    =
    \boldsymbol{\theta}_t
    +
    k_a \mathbf{a}_t,
    \label{eq:action}
\end{equation}
where $\boldsymbol{\theta}_t$ is the measured joint configuration and $k_a$ is the action scale.

\noindent\textbf{Reward Function:}
The total reward $r_t$ combines the task reward $r_t^{\mathrm{task}}$ and the adversarial gait reward $r_t^{p}$:
\begin{equation}
    r_t
    =
    r_t^{\mathrm{task}}
    +
    r_t^{p}.
    \label{eq:total_reward}
\end{equation}
The task reward includes command tracking and penalties for body motion, joint actuation, and action variation, as detailed in Table~\ref{table:rewards}.
The gait reward $r_t^p$ is derived from flat-ground 3D-pedal wave reference motions through AMP (Section~\ref{subsec:pedal_gait}).
\begin{table}[b]
    \centering
    \footnotesize
    \renewcommand{\arraystretch}{1.4} %
    \caption{Reward terms and weights. $v_\parallel$, $v_\perp$: body velocity along and across the commanded heading, respectively.}
    \label{table:rewards}
    \begin{tabular}{llc}
        \toprule
        \textbf{Reward Term} & \textbf{Formulation} & \textbf{Weight} ($\boldsymbol{w}$) \\[1.4pt]
        \midrule
        Lin. velocity tracking & $\exp \left( -\frac{\|\boldsymbol{v}_{xy}^{cmd} - \boldsymbol{v}_{xy}\|^2}{0.08} \right)$ & $1.5$ \\
        Ang. velocity tracking & $\exp \left( -\frac{(\omega_{z}^{cmd} - \omega_{z})^2}{0.08} \right)$ & $1.0$ \\
        Forward progress & $\mathrm{clip}\left( v_\parallel / v_x^{cmd},\, -1,\, 1 \right)$ & $1.0$ \\
        Lateral drift & $\max \left( |v_\perp| - 0.1,\, 0 \right)^2$ & $-5.0$ \\
        Vertical velocity & $v_z^2$ & $-10.0$ \\
        Ang. velocity (xy) & $\|\boldsymbol{\omega}_{xy}\|^2$ & $-5.0$ \\
        Joint torque & $\|\boldsymbol{\tau}\|^2$ & $-2.0 \times 10^{-4}$ \\
        Joint acceleration & $\|\ddot{\mathbf{q}}\|^2$ & $-1.25 \times 10^{-7}$ \\
        Action rate & $\|\mathbf{a}_t - \mathbf{a}_{t-1}\|^2$ & $-0.01$ \\
        \bottomrule
    \end{tabular}
\end{table}
\subsection{3D-Pedal Wave Gait Reward}\label{subsec:pedal_gait}
\begin{table}[!b]
\centering
\caption{Parameters of the reference 3D-pedal wave.}
\label{tab:pedal_params}
\setlength{\tabcolsep}{4pt}
\begin{tabular}{lc@{\hspace{10pt}}lc}
\toprule
Parameter & Value & Parameter & Value \\
\midrule
$\alpha_y$ & $\pi/2.5$~rad & $b_p$ & 1.1~rad/m \\
$\alpha_p$ & $\pi/4$~rad & $w_n$ & 1.6 \\
$b_y$ & 0 & $l_{\mathrm{link}}$ & 0.09~m \\
\bottomrule
\end{tabular}
\end{table}

We use flat-ground 3D-pedal wave motions as reference data for AMP.
The discriminator evaluates the similarity between reference and policy-generated state transitions, providing a gait reward that encourages coordinated undulation while allowing terrain-dependent deviations from the reference motion.

To construct the reference dataset, we generate joint-angle trajectories from an analytic body-curve model and execute them in simulation on flat ground.
Following the dorsal curve formulation~\cite{yamada}, the yaw-plane and pitch-plane curvatures, $\kappa_y(s)$ and $\kappa_p(s)$, are defined along the arc-length coordinate $s$ as follows:
\begin{equation}
\left\{
    \begin{aligned}
    & \kappa_y(s) = \frac{\pi \alpha_y}{2l} \sin \left( \frac{\pi s}{2l} \right) + b_y, \\
    & \kappa_p(s) = \frac{\pi \alpha_p}{2l} \sin \left( 2 \frac{\pi s}{2l} + \frac{\pi}{2} \right) + b_p.
    \end{aligned}
\right.
\end{equation}
Here, $\alpha_y$ and $\alpha_p$ denote the maximum yaw and pitch deflection angles of the body tangent from the travel direction. They determine the amplitudes of lateral and vertical undulation, respectively. The terms $b_y$ and $b_p$ denote offsets for turning and climbing, respectively. Furthermore, $l$ signifies the quarter-cycle length of the undulatory wave. We determine this parameter using the total robot length $l_{\mathrm{link}}n$ and the desired wave number $w_n$:
\begin{equation}
l = \frac{l_{\mathrm{link}}n}{4w_n}.
\end{equation}

The robot utilizes alternating pitch and yaw joints with a link distance $l_{\mathrm{link}}$ (Fig.~\ref{fig:method_overview}, top left). Target angles $\theta_i$ for the $i$-th joint are derived by integrating continuous curvature over the corresponding segment. Following the geometric relationship $d\theta = \kappa ds$, these angles are determined as follows:
\begin{equation}
  \theta_i =
  \begin{cases}
    \int_{s_h + (i-1)l_{\mathrm{link}}}^{s_h + (i+1)l_{\mathrm{link}}} \kappa_p(s) ds & (i: \text{odd}), \\
    \int_{s_h + (i-1)l_{\mathrm{link}}}^{s_h + (i+1)l_{\mathrm{link}}} \kappa_y(s) ds & (i: \text{even}).
  \end{cases}
\end{equation}
Here, $s_h$ represents the arc-length coordinate of the robot's head. Updating $s_h$ over time implements a shift control mechanism. This process propagates the undulatory wave from the head to the tail.
Table~\ref{tab:pedal_params} lists the parameters of the reference gait.

The discriminator state is defined as
\begin{equation}
    \mathbf{s}_t
    =
    \left(
    \boldsymbol{\theta}_t,
    \dot{\boldsymbol{\theta}}_t,
    \boldsymbol{v}_t,
    \boldsymbol{\omega}_t
    \right),
\end{equation}
where $\boldsymbol{\theta}_t$ and $\dot{\boldsymbol{\theta}}_t$ denote the joint angles and joint velocities, respectively, and $\boldsymbol{v}_t$ and $\boldsymbol{\omega}_t$ denote the linear and angular velocities expressed in the Snake Base Estimator frame (Section~\ref{subsec:estimator}).
It excludes the base height, gravity direction, and link positions, so that the flat-ground reference can judge the gait pattern without penalizing climbing.
The reference dataset $d_M$ consists of transitions $\xi_t^* = (\mathbf{s}_t^*, \mathbf{s}_{t+1}^*)$ of these discriminator states recorded while executing the 3D-pedal wave on flat ground.
Similarly, state transitions $\xi_t = (\mathbf{s}_t, \mathbf{s}_{t+1})$ from agent interaction are stored in another dataset $d_\pi$.
A discriminator $D(\xi_t)$ distinguishes between these two datasets.
We optimize $D$ by minimizing the following GAN-based loss function \cite{gan}:
\begin{equation}\label{eq:amp_loss}
  \begin{aligned}
    \mathcal{L}_{AMP}(D) =
    & -\mathbb{E}_{\xi_t^* \sim d_M} \left[ \log ( D(\xi_t^*)) \right] \\
    & -\mathbb{E}_{\xi_t \sim d_\pi} \left[\log (1 - D(\xi_t))\right] \\
    & + \frac{w_{gp}}{2} \mathbb{E}_{\xi_t^* \sim d_M} \left[ \| \nabla_\xi D(\xi) |_{\xi=\xi_t^*} \|^2 \right],
  \end{aligned}
\end{equation}
where $w_{gp}$ is a positive weighting constant.
The final 3D-pedal wave gait reward $r_t^p$ is derived from the discriminator output:
\begin{align}
    r_t^p &= -w_p \ln(1 - D(\xi_t)),
\end{align}
where $w_p$ is a positive scaling constant.

\begin{figure}[t]
  \centering
  \includegraphics[width=0.75\linewidth]{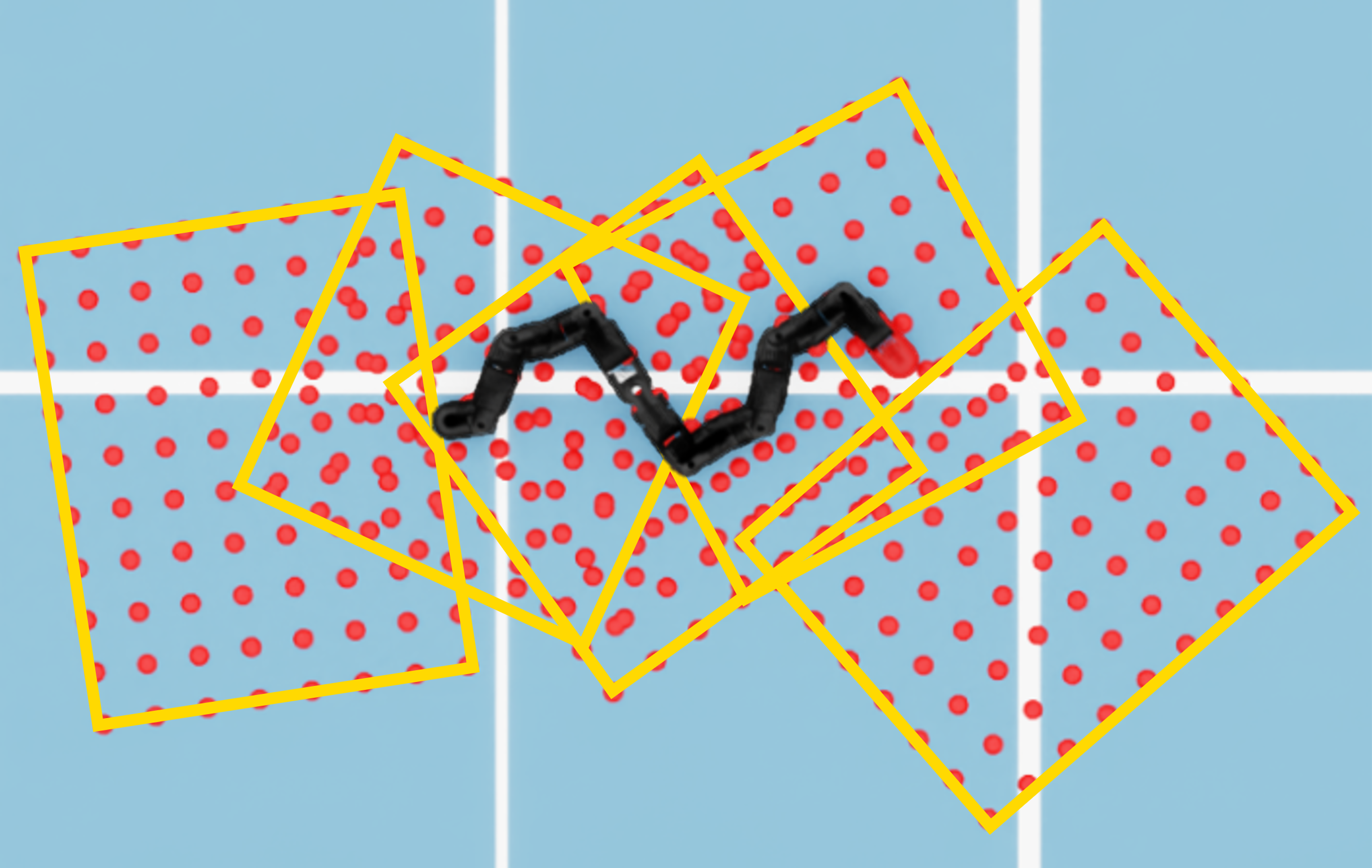}
  \caption{Distributed height-map sampling. Local height scans (red dots) are acquired at five segments along the body and provided to the critic as a privileged observation.}
  \label{fig:height_map}
\end{figure}
\begin{figure*}[t]
  \centering
  \includegraphics[width=\linewidth]{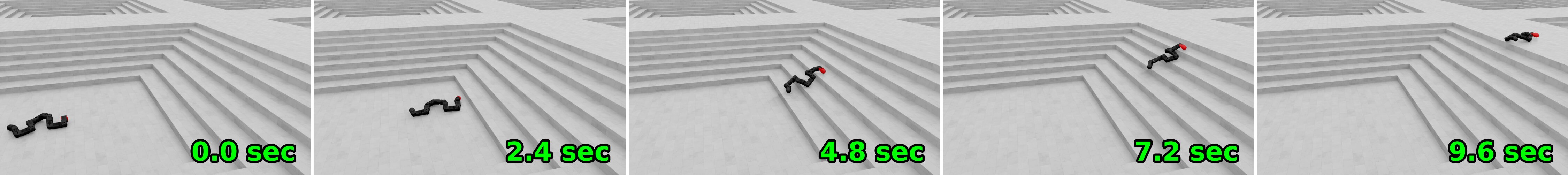}\\[2mm]
  \includegraphics[width=\linewidth]{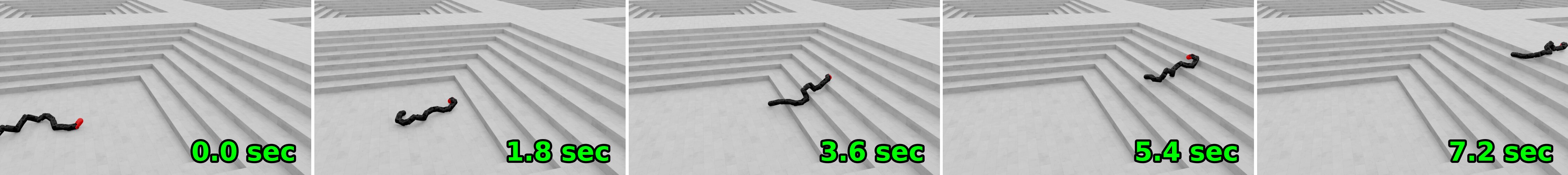}\\[2mm]
  \includegraphics[width=\linewidth]{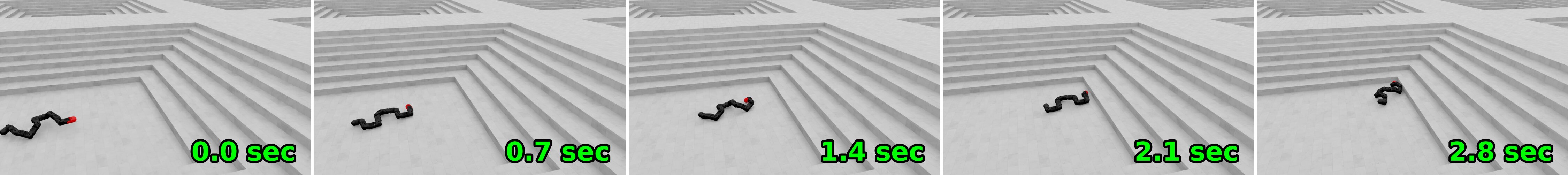}
  \caption{Stair climbing in simulation. Top: Ours. Middle: Ours w/o AMP. Bottom: open-loop 3D-pedal wave.}
  \label{fig:stair_comparison}
\end{figure*}
\begin{figure}[t]
  \centering
  \includegraphics[width=\linewidth]{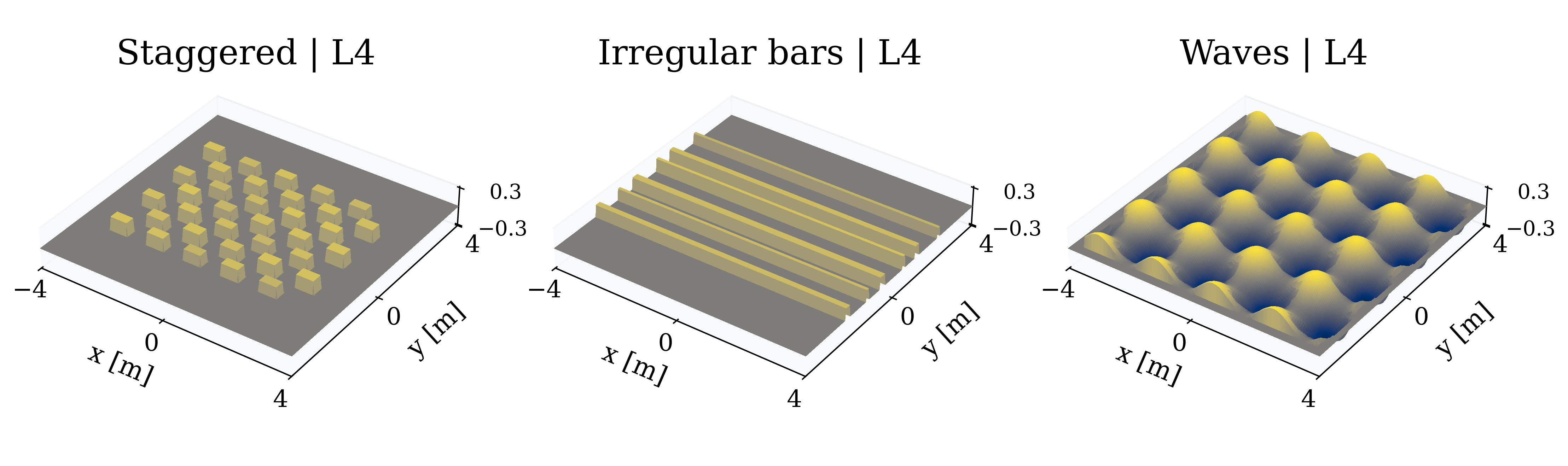}
  \caption{Unseen terrain families, which are not used in training, at the highest difficulty level (L4): staggered, irregular bars, and waves.}
  \label{fig:meshes}
\end{figure}
\subsection{Snake Base Estimator}\label{subsec:estimator}
Conventional legged robots typically represent whole-body motion using a single base link. In contrast, a snake robot has a highly articulated body that continuously deforms during undulatory locomotion. Therefore, the state of any single link does not adequately represent the motion of the entire robot. To address this issue, we introduce Snake Base Estimator, which builds on the virtual chassis~\cite{rollinson_vc} and provides a virtual base state for reinforcement learning.

Let $\boldsymbol{p}_i \in \mathbb{R}^3$ denote the position of the $i$-th link in the world frame. We define the virtual base position $\boldsymbol{p}_{\mathrm{com}}$ as the geometric center of all $n$ link positions. The principal axes of the centered link positions are obtained using singular value decomposition (SVD)~\cite{rollinson_vc}:
\begin{equation}
    \boldsymbol{p}_{\mathrm{com}} = \frac{1}{n} \sum_{i=1}^{n} \boldsymbol{p}_i, \qquad
    \begin{bmatrix} (\boldsymbol{p}_1 - \boldsymbol{p}_{\mathrm{com}})^\top \\ \vdots \\ (\boldsymbol{p}_n - \boldsymbol{p}_{\mathrm{com}})^\top \end{bmatrix}
    = \mathbf{U} \mathbf{S} \mathbf{V}^\top,
\end{equation}
where $\mathbf{V} = [\boldsymbol{v}_1\ \boldsymbol{v}_2\ \boldsymbol{v}_3]$ contains the principal axes as its columns, ordered by decreasing singular value. We use the first two principal axes, $\boldsymbol{v}_1$ and $\boldsymbol{v}_2$, to construct the virtual base orientation.

Because the signs of the singular vectors are ambiguous, we resolve them using the robot geometry. We first orient $\boldsymbol{v}_1$ so that it points from the tail toward the head, and then choose the sign of $\boldsymbol{v}_2$ such that $\boldsymbol{v}_1 \times \boldsymbol{v}_2$ points upward. This removes the $180^\circ$ frame flips caused by the sign ambiguity of the SVD. The resulting base rotation matrix and orientation are
\begin{equation}
    \mathbf{R}_{\mathrm{com}} = [\boldsymbol{v}_1\ \ \boldsymbol{v}_2\ \ \boldsymbol{v}_1 \times \boldsymbol{v}_2], \qquad
    \boldsymbol{q}_{\mathrm{com}} = \mathrm{Quat}(\mathbf{R}_{\mathrm{com}}),
\end{equation}
where $\mathrm{Quat}: SO(3) \to \mathbb{H}^1$ maps a rotation matrix to a unit quaternion.

We estimate the raw linear and angular velocities in the world frame using temporal differences:
\begin{equation}
    \boldsymbol{v}^{w}_{\mathrm{raw},t} = \frac{\boldsymbol{p}_{\mathrm{com},t} - \boldsymbol{p}_{\mathrm{com},t-1}}{\Delta t}, \qquad
    \boldsymbol{\omega}^{w}_{\mathrm{raw},t} = 2 \frac{\mathrm{Log}(\Delta \boldsymbol{q}^{w})}{\Delta t},
\end{equation}
where $\Delta \boldsymbol{q}^{w} = \boldsymbol{q}_{\mathrm{com},t} \otimes \boldsymbol{q}^{*}_{\mathrm{com},t-1}$, $\otimes$ denotes quaternion multiplication, and $(\cdot)^*$ denotes quaternion conjugation. The logarithmic map $\operatorname{Log}:\mathbb{H}^1\to\mathbb{R}^3$ returns half the rotation vector.

To suppress high-frequency noise from temporal differencing, we apply a first-order low-pass filter:
\begin{equation}
\begin{aligned}
    \boldsymbol{v}^{w}_{t} &= \alpha_v \boldsymbol{v}^{w}_{t-1} + (1 - \alpha_v) \boldsymbol{v}^{w}_{\mathrm{raw},t}, \\
    \boldsymbol{\omega}^{w}_{t} &= \alpha_\omega \boldsymbol{\omega}^{w}_{t-1} + (1 - \alpha_\omega) \boldsymbol{\omega}^{w}_{\mathrm{raw},t},
\end{aligned}
\end{equation}
where $\alpha_v, \alpha_\omega \in [0, 1)$ are the smoothing coefficients.

Finally, the filtered velocities and the gravity vector are projected into the local virtual-base frame:
\begin{equation}
\begin{aligned}
    \boldsymbol{v}_{t} &= \boldsymbol{q}^{*}_{\mathrm{com},t} \otimes \boldsymbol{v}^{w}_{t} \otimes \boldsymbol{q}_{\mathrm{com},t}, \quad
    \boldsymbol{\omega}_{t} = \boldsymbol{q}^{*}_{\mathrm{com},t} \otimes \boldsymbol{\omega}^{w}_{t} \otimes \boldsymbol{q}_{\mathrm{com},t}, \\
    \boldsymbol{g}_{t} &= \boldsymbol{q}^{*}_{\mathrm{com},t} \otimes \boldsymbol{g}^{w} \otimes \boldsymbol{q}_{\mathrm{com},t},
\end{aligned}
\end{equation}
where $\boldsymbol{g}^{w} = [0, 0, -1]^\top$ is the unit gravity vector in the world frame.

Because Snake Base Estimator uses link poses available only in simulation, its outputs are treated as privileged information. They are used as critic observations and as targets for command-tracking rewards.

\subsection{Height-Map Observation for Snake Robot}\label{subsec:heightmap}
We provide the critic with local terrain information as a privileged observation.
Unlike legged robots, which sample terrain heights beneath a single base link, a snake robot has an elongated body that requires multi-point sampling.
As illustrated in Fig.~\ref{fig:height_map}, we attach $N = 5$ height scanners along the body (the head, three trunk segments, and the tail) and acquire a local height scan at each.
Each scanner samples a yaw-aligned grid with a resolution of 0.1~m, covering $0.7 \times 0.9$~m at the head and tail and $0.7 \times 0.7$~m at the trunk segments.
The terrain observation $\mathbf{h}_t$ at time $t$ is defined as the tuple of these local samples:
\begin{equation}
  \mathbf{h}_t = (\mathbf{h}_t^1, \mathbf{h}_t^2, \dots, \mathbf{h}_t^N),
\end{equation}
where $\mathbf{h}_t^i$ denotes the height samples of the $i$-th segment.
This distributed perception allows the critic to monitor upcoming terrain, assess the grounding of the tail, and perceive the shape of obstacles straddled by the body.
Because terrain heights are unavailable on the physical robot, $\mathbf{h}_t$ is used only by the critic during training and is never observed by the actor.

\section{EXPERIMENTS AND RESULTS}
\begin{table*}[t]
\centering
\caption{Traversal success rate (\%) on known (left) and unseen (right) terrains. Height denotes obstacle height; bold marks the best result per row.}
\label{tab:success}
\includegraphics[width=\linewidth]{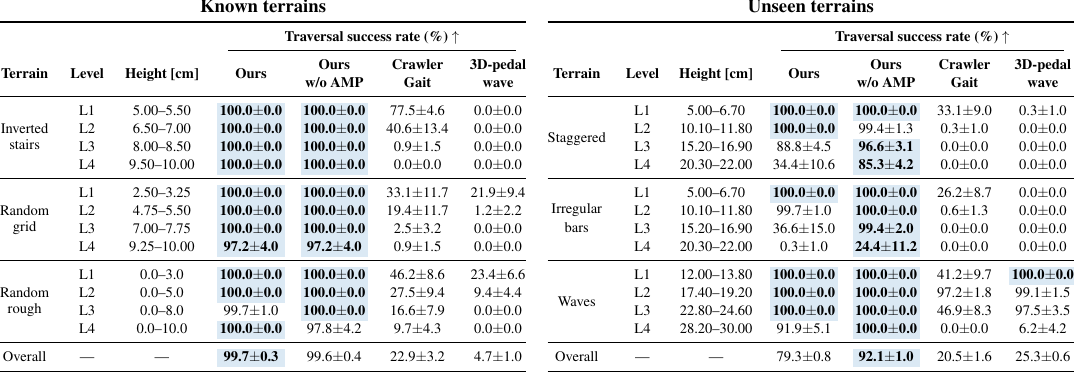}
\end{table*}
We train our policy in Isaac Lab~\cite{isaaclab} with 4,096 parallel environments for 3,000 iterations.
Each run takes approximately 2.4~h on a single NVIDIA RTX 5080 GPU, and the controller operates at 33.3~Hz.
The actor and critic use multilayer perceptrons (MLPs) with hidden-layer sizes [512, 256, 128], and the discriminator uses an MLP with hidden-layer sizes [1024, 512].
We set $w_p = 3.0$ and $w_{gp} = 10$.
The robot has 16 joints, a total length of approximately 1.5~m, a body diameter of 70~mm, and a mass of 1.7~kg.
Training follows the adaptive terrain curriculum of Rudin et al.~\cite{rudin}.

All ablations use the same training configuration as Ours except for the explicitly removed component.
We compare the following configurations:
\begin{itemize}
    \item \textbf{Ours:} The full policy with the 3D-pedal wave gait reward.
    \item \textbf{Ours w/o AMP:} An ablated policy trained with the task rewards only, without the AMP gait reward.
    \item \textbf{Baseline (crawler-gait):} An open-loop geometric crawler-gait controller~\cite{crawler_gait} with fixed shape parameters across all terrains. We use $h = 0.20$~m, $w = 0.25$~m, $d = 0.20$~m, and a curve-shift rate of $-0.75$~m/s.
    \item \textbf{Baseline (3D-pedal wave):} An open-loop controller that directly executes the analytic 3D-pedal wave without terrain-dependent adaptation.
\end{itemize}

\subsection{Terrain-Adaptive Stair Climbing}\label{subsec:stairs}

We begin with stair climbing to understand how the proposed policy adapts its body motion while preserving gait coordination.
The proposed policy adjusts its body configuration to the steps while maintaining coordinated undulation (Fig.~\ref{fig:stair_comparison}, top).
Ours w/o AMP also climbs the stairs, but its body curls into an unnatural shape and the coordinated undulation is lost (Fig.~\ref{fig:stair_comparison}, middle).
In contrast, the 3D-pedal wave baseline executes the predefined motion without terrain-dependent adaptation and becomes stuck at the step edges (Fig.~\ref{fig:stair_comparison}, bottom).
These results suggest that terrain adaptation through RL is indispensable for traversal, while the gait reward is what preserves the undulatory structure of the motion.

\subsection{Rough-Terrain Traversal}\label{subsec:heldout}
We evaluate each method on a 5.6-m course at a commanded forward velocity of 0.5~m/s.
An episode lasts at most 18~s.
It succeeds if all links cross the exit line without leaving the allowed lateral range.
For each terrain--difficulty pair we run 320 episodes across ten evaluation seeds.
We report 95\% confidence intervals obtained by bootstrapping the seeds.

Table~\ref{tab:success} (left) summarizes the results for the known terrains.
Ours and Ours w/o AMP both reach nearly 100\% at every difficulty level, while the geometric baselines mostly fail, succeeding only at the easiest levels or with low rates.
Both learned policies therefore traverse these terrains without per-terrain gait design, and differ little in success rate.

Table~\ref{tab:success} (right) reports the results for the unseen terrains (Fig.~\ref{fig:meshes}).
Both learned policies generalize to the easier levels of all three families.
The geometric baselines fail almost entirely on the staggered and irregular-bar terrains.
On waves, however, the 3D-pedal wave traverses L1--L3 and outperforms the crawler gait, which performs better on the known terrains (Table~\ref{tab:success}, left).
This difference may be explained by two factors.
First, the 16-joint robot cannot accurately reproduce the multiple-arc body shape required by the crawler gait.
Second, the periodic shape of the 3D-pedal wave is geometrically well matched to the wave terrain.
The two learned policies differ mainly at the highest levels of the staggered and irregular-bar terrains.
There, Ours w/o AMP reaches 92.1\% overall, compared with 79.3\% for Ours.
However, this advantage is limited to simulation.
The ablated policy loses the traveling-wave structure of the reference gait (Secs.~\ref{subsec:fourier} and \ref{subsec:mechanics}) and fails to climb a step on the physical robot (Sec.~\ref{subsec:hardware}).
These results indicate that AMP acts as a motion-structure regularizer rather than a mechanism for maximizing traversal success.

\subsection{Gait Rhythm Analysis}\label{subsec:fourier}
\begin{figure}[t]
  \centering
  \includegraphics[width=\linewidth]{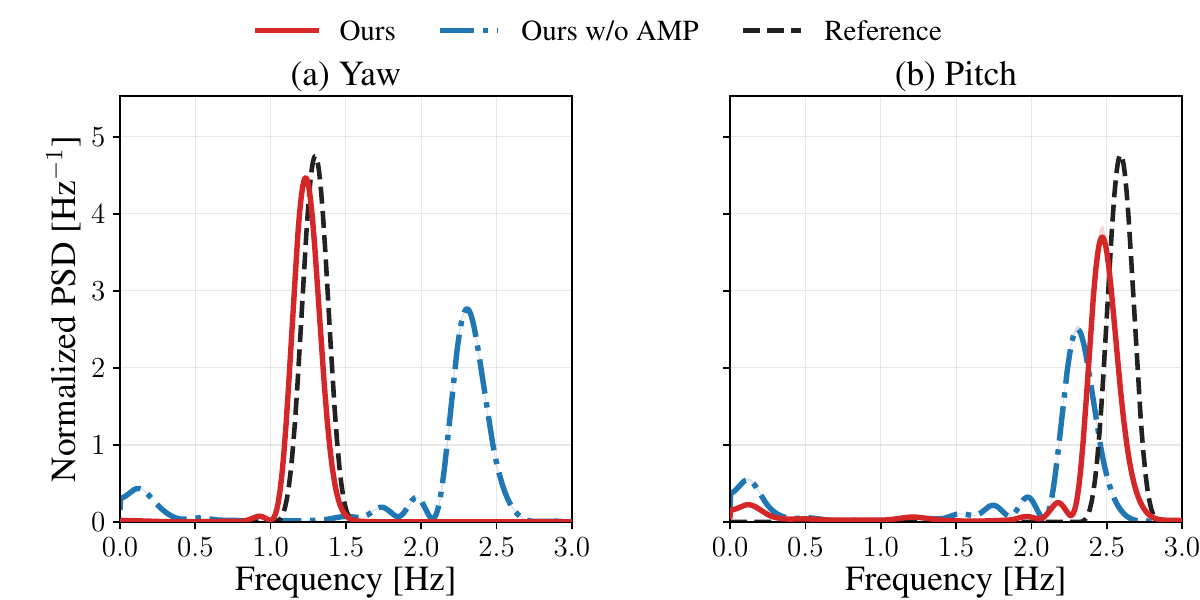}
  \caption{Gait rhythm on inverted stairs. (a) Yaw and (b) pitch joint-angle power spectral densities normalized to unit area for Ours, Ours w/o AMP, and the steady-state 3D-pedal wave reference.}
  \label{fig:fourier_pdf}
\end{figure}

To characterize the trade-off observed in Sec.~\ref{subsec:heldout}, we analyze how the gait reward affects the rhythmic structure of locomotion.
Ours and Ours w/o AMP are evaluated on inverted stairs (L3) under a 0.5~m/s command using 12 trajectories across three evaluation seeds.
We compute mean-centered Hann periodograms from 240-sample joint-angle windows and average them separately over the eight pitch and eight yaw joints.
The spectra are normalized to unit area and compared with the steady-state 3D-pedal wave reference.

As shown in Fig.~\ref{fig:fourier_pdf}, Ours exhibits dominant pitch and yaw frequencies of 2.47 and 1.23~Hz, close to the reference frequencies of 2.59 and 1.30~Hz, respectively.
It also preserves the characteristic 2:1 pitch-to-yaw frequency ratio of the 3D-pedal wave.
In contrast, Ours w/o AMP exhibits dominant peaks at approximately 2.3~Hz for both pitch and yaw, losing this ratio.
The difference is particularly clear in the yaw joints.
Ours w/o AMP oscillates at a substantially higher frequency than the reference while exhibiting a smaller amplitude, with a joint-angle RMS of 0.46~rad compared with 1.23~rad for Ours.
This behavior indicates high-frequency, low-amplitude yaw jitter rather than the large-amplitude lateral undulation of the 3D-pedal wave.
Thus, while removing the gait reward improves traversal success on the most difficult unseen terrains, it also replaces the characteristic temporal structure of the motion prior with high-frequency jitter.

\subsection{Motion Smoothness}\label{subsec:mechanics}
\begin{figure}[t]
  \centering
  \includegraphics[width=\linewidth]{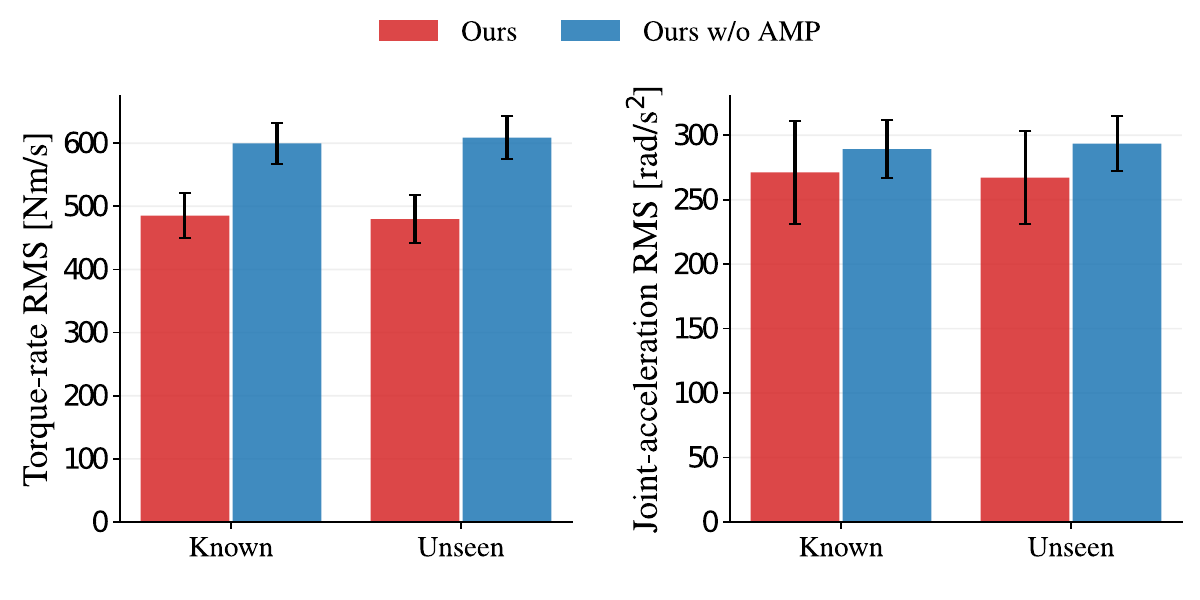}
  \caption{Torque-rate RMS and joint-acceleration RMS of Ours and Ours w/o AMP on known and unseen terrains. Error bars denote the standard deviation across evaluation seeds.}
  \label{fig:mechanics}
\end{figure}
\addtocounter{figure}{2}
\begin{figure*}[!t]
  \centering
  \includegraphics[width=\linewidth]{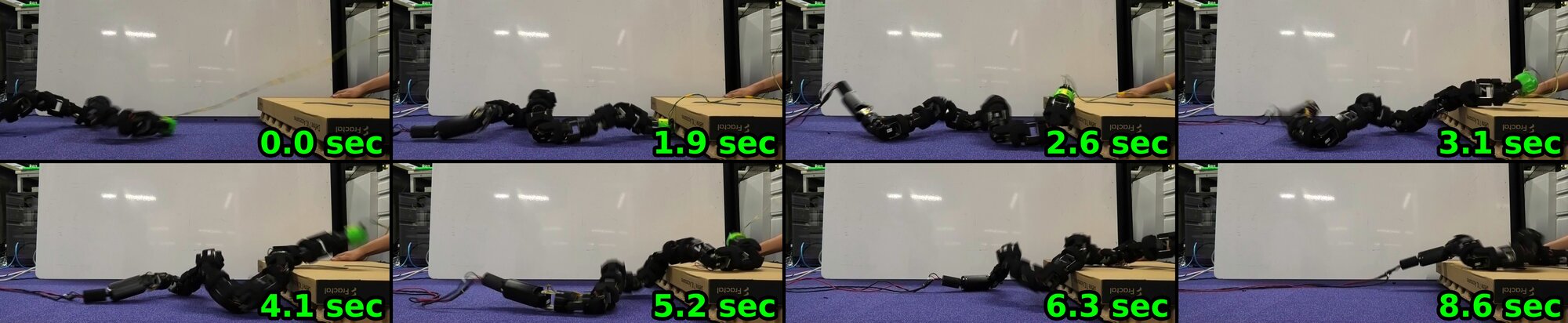}\\[2mm]
  \includegraphics[width=\linewidth]{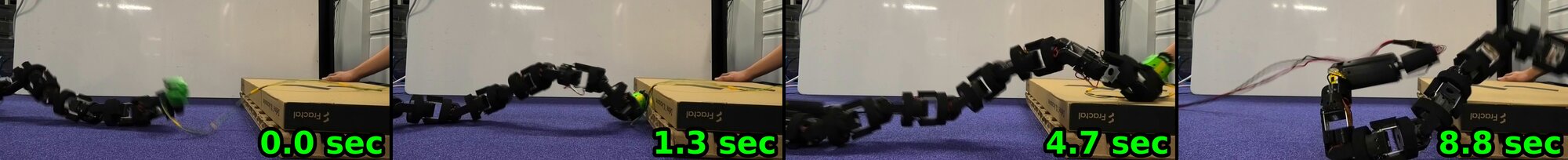}\\[2mm]
  \includegraphics[width=\linewidth]{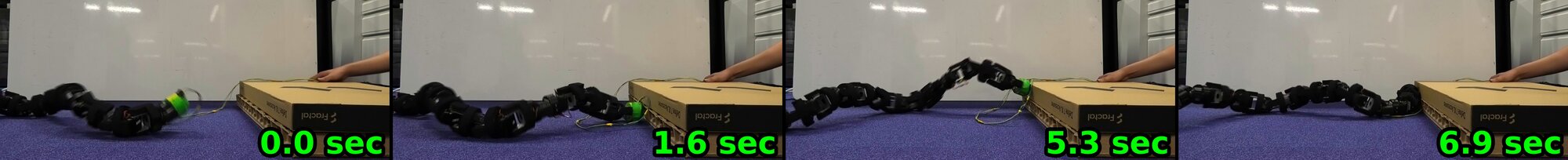}
  \caption{Hardware comparison on a step obstacle. Top two rows: Ours traverses the step. Third row: Ours w/o AMP becomes caught on the step edge. Bottom row: the open-loop 3D-pedal wave becomes stuck.}
  \label{fig:hardware}
\end{figure*}
\addtocounter{figure}{-3}
\begin{figure}[t]
  \centering
  \includegraphics[width=\linewidth]{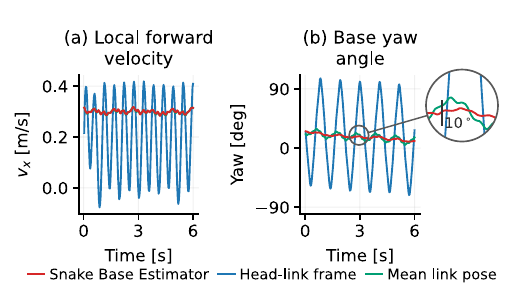}
  \caption{Base-frame comparison on the open-loop 3D-pedal wave on flat ground. (a) Local forward velocity and (b) yaw angle relative to the travel direction for the head-link frame, the mean link pose, and Snake Base Estimator. The circle magnifies the whole-body frames.}
  \label{fig:base_frame}
\end{figure}

We next examine whether this difference in gait structure is also reflected in actuation and joint-motion smoothness.
We evaluate torque-rate RMS and joint-acceleration RMS at the 0.005~s physics step over matched 7.2~s windows across three evaluation seeds.

As shown in Fig.~\ref{fig:mechanics}, Ours reduces torque-rate RMS by 19.1\% and 21.2\%, and joint-acceleration RMS by 6.2\% and 9.0\%, on known and unseen terrains, respectively.
These reductions indicate that the gait reward suppresses abrupt torque changes and rapid joint accelerations, resulting in smoother actuation and joint motion.
This behavior may also reduce rapid dynamic loading on the actuators and drivetrain.

Together with the gait-rhythm analysis, these results clarify the trade-off observed in Sec.~\ref{subsec:heldout}.
Removing the gait reward gives the policy greater freedom to maximize traversal success on the most difficult unseen terrains, whereas AMP favors coordinated and smoother locomotion at the cost of some traversal performance.

\subsection{Snake Base Estimator Analysis}\label{subsec:baseframe}

To assess the stability of Snake Base Estimator, we compare it with the head-link frame and the mean link pose during the 3D-pedal wave on flat ground (Fig.~\ref{fig:base_frame}).
The mean link pose uses the geometric center of the link positions and the normalized mean of the link quaternions.
The head-link frame strongly reflects periodic undulation, with forward velocity varying from 0 to 0.45~m/s and yaw spanning approximately $\pm 80^\circ$.
The mean link pose reduces these oscillations but retains a yaw-rate RMS of 0.20~rad/s, whereas Snake Base Estimator reduces it to 0.02~rad/s and remains aligned with the travel direction.
This suggests that Snake Base Estimator suppresses gait-induced frame oscillations and provides a stable whole-body motion representation.

\subsection{Distributed Height-Map Representation}\label{subsec:heightmap_exp}
\begin{figure}[t]
  \centering
  \includegraphics[width=\linewidth]{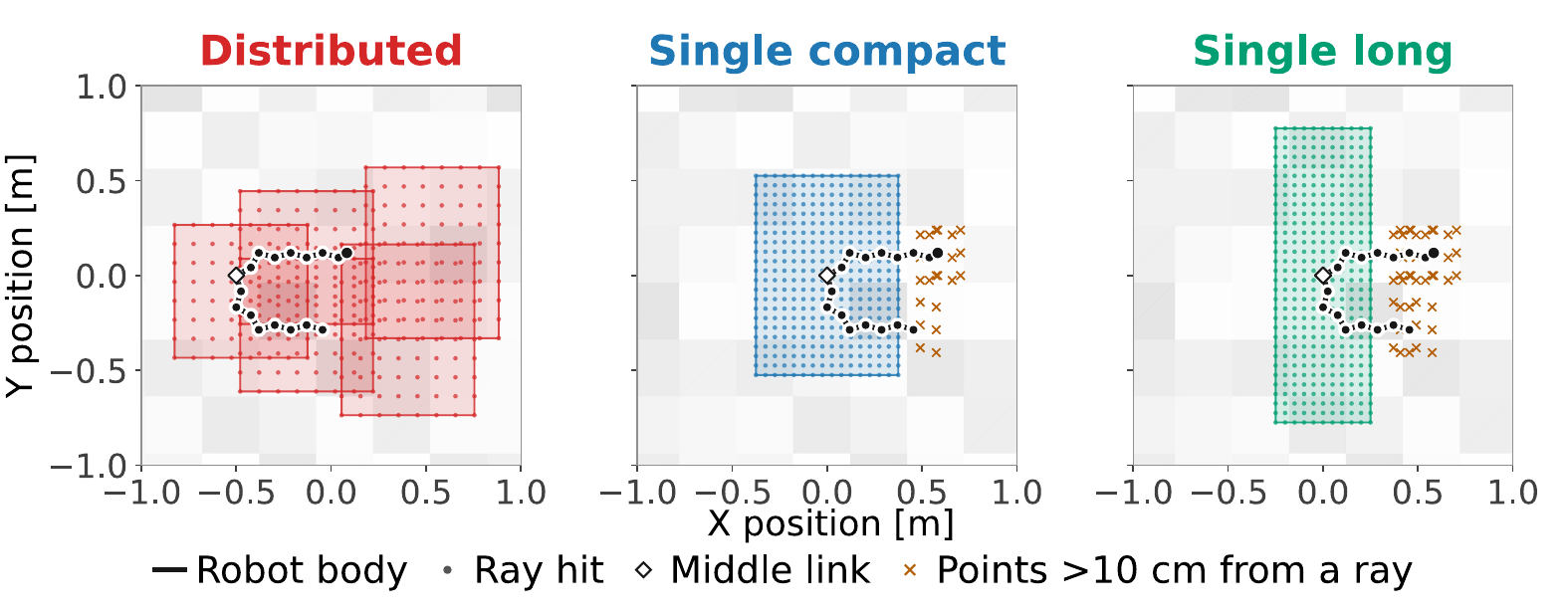}
  \caption{Height-map footprints in the U-shaped posture (dots: ray-hit heights, red: body). The distributed patches follow the body, whereas a single map centered on the middle link covers regions away from it.}
  \label{fig:footprints}
\end{figure}
\begin{table}[t]
\centering
\caption{Terrain-representation accuracy in the U-shaped posture (five terrain seeds, 64 placements each).}
\label{tab:heightmap}
\includegraphics[width=\linewidth]{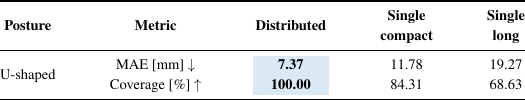}
\end{table}
We evaluate the distributed height-map against two single height-maps centered on the middle link using a U-shaped snake robot on random-grid terrain.
All configurations use the same 0.1~m spacing and 352 rays.
We evaluate the height-maps at 153 points around the body.
Coverage is defined as the fraction of points with a valid ray hit within 0.10~m, while MAE is the mean absolute terrain-height error to the nearest valid ray hit.

As shown in Table~\ref{tab:heightmap} and Fig.~\ref{fig:footprints}, the distributed height-map achieves the lowest MAE of 7.4~mm and full coverage.
Its sampling regions remain aligned with the curved body, whereas a single height-map places many samples away from the robot.
These results indicate that distributed height-map sampling provides a terrain representation better suited to the elongated and highly articulated body of a snake robot.

\subsection{Hardware Experiments}\label{subsec:hardware}
Finally, we deploy the policies trained in simulation on a physical snake robot without fine-tuning.
The robot uses 16 DYNAMIXEL XH430-V350-R servomotors arranged in alternating pitch and yaw joints, with a body diameter of 70~mm.
The policies use only joint states obtained from the servomotors and measurements from a head-mounted IMU during deployment.

Although Ours w/o AMP achieves higher traversal success on the most difficult unseen terrains in simulation, this advantage does not carry over to the physical step experiment.
We compare the proposed policy with Ours w/o AMP and the 3D-pedal wave on a 100-mm step obstacle (Fig.~\ref{fig:hardware}).
The 3D-pedal wave becomes stuck because its predefined motion cannot adapt to the obstacle.
Ours w/o AMP also fails to traverse the step.
Without the motion prior, the body loses coordinated undulation and forms a locally curved configuration that catches on the step edge, preventing further forward motion.
In contrast, the proposed policy adapts its body configuration while maintaining coordinated undulation, allowing it to climb over the obstacle and continue forward.
These results suggest that the motion structure preserved by AMP becomes important when transferring the learned locomotion to the physical robot.

\section{LIMITATIONS}

The proposed controller relies only on proprioceptive observations during deployment and therefore cannot directly perceive upcoming terrain.
As a result, it reacts to obstacles only after their effects appear in the joint states and cannot anticipate or avoid terrain features in advance.

The current motion prior is limited to a single 3D-pedal wave, which may not be sufficient for terrains that require fundamentally different gaits.
This limitation is also reflected in the unseen-terrain results, where removing AMP improves traversal success on the most difficult terrains.
The current prior can therefore restrict adaptation when the policy must substantially deviate from the reference gait.
More challenging terrains, such as pipe-climbing environments, may require qualitatively different gaits that cannot be represented by the current prior.
Extending the framework to incorporate multiple motion priors and gait transitions for such challenging terrains remains future work.

\section{CONCLUSIONS}

We presented a proprioception-only RL framework that uses an analytic 3D-pedal wave as a motion prior for terrain-adaptive snake locomotion.
The resulting single policy traverses challenging terrains without explicit gait switching or terrain-specific parameter tuning.
Although removing AMP increases the unseen-terrain success rate from 79.3\% to 92.1\% in simulation, it also disrupts the rhythmic structure of the reference gait and increases high-frequency joint motion.
In contrast, the proposed motion prior preserves coordinated undulation and promotes smoother actuation.
The physical step experiment further suggests that preserving this motion structure can be beneficial for sim-to-real deployment.
These results demonstrate that analytic gaits can serve as effective motion-structure priors for terrain-adaptive snake locomotion.

\vfuzz=11pt

\end{document}